\documentclass[10pt,twocolumn,letterpaper]{article}

\usepackage[pagenumbers]{cvpr}      
\definecolor{cvprblue}{rgb}{0.21,0.49,0.74}
\usepackage[pagebackref,breaklinks,colorlinks,allcolors=cvprblue]{hyperref}
\usepackage{booktabs}
\usepackage{graphicx}
\usepackage{multirow}
\usepackage{makecell}
\usepackage{pifont}
\usepackage{xcolor}

\title{DACE-Bench: Evaluating Vision-Language Models in Dentistry from Atomic Capabilities to Composite Clinical Tasks}

\author{
Runze Lu$^{1}$,
Lunchen Xie$^{2}$,
Haoyu Wang$^{1}$,
Shuhan Cao$^{1}$,
Jiankun Zhu$^{1}$,\\
Zehua Jin$^{2}$,
Fan Zhang$^{2}$,
Linxin Yang$^{1,3}$,
Ye Luo$^{1}$,
Yubo Xu$^{2}$,
Qingjiang Shi$^{1}$\thanks{Corresponding author.}\\
$^{1}$Tongji University\\
$^{2}$Shanghai East Hospital\\
$^{3}$Shenzhen Research Institute of Big Data
}

\begin{document}
\maketitle
\begin{abstract}
Vision-language models (VLMs) are increasingly applied to dental image interpretation and clinical decision-making. However, evaluating isolated capabilities does not reveal whether models can integrate them in clinical cases, while case-level evaluation alone cannot identify capability-specific weaknesses. To bridge this gap, we present DACE-Bench, a dental benchmark with two complementary tiers. The atomic tier comprises 903 cases from 12 public datasets, covering seven capability domains and 21 atomic tasks. The composite tier contains 200 cases from 158 patients across ten clinical scenarios, assessing the integration of multiple capabilities in clinical decision-making. All benchmark cases are constructed by dentists, who also provide expert responses for the human baseline. We further introduce a within-case paired protocol using clinician-annotated intermediate facts to examine how models utilize intermediate evidence. Across 17 VLMs, performance remains substantially below the human expert baseline. Atomic scores closely track corresponding composite outputs, while clinician-provided intermediate facts yield output-specific gains. Further experiments reveal persistent limitations of current VLMs in anatomical assignment and response relevance.
\end{abstract}
\vspace{-0.5cm}
\section{Introduction}
\label{sec:intro}
Vision-language models (VLMs) have demonstrated growing capabilities in integrating medical images and clinical text for tasks beyond image description, including report generation, differential diagnosis, and treatment decision support~\cite{li2023llava,moor2023med,chen2024chexagent,sellergren2025medgemma,xu2026lingshu}. Dentistry presents a demanding setting for evaluating these capabilities. A single clinical visit may involve intraoral photographs, periapical and panoramic radiographs, and cephalograms, which provide complementary views of a patient's oral condition and must be interpreted alongside symptoms and examination records. Clinical decisions require models to detect abnormalities, localize them to specific teeth, assess their significance, distinguish current conditions from previous treatments, and determine whether the available evidence supports a diagnosis or treatment recommendation.

Existing dental benchmarks have expanded VLM evaluation across imaging modalities, task categories, and clinical contexts. Image-centered benchmarks assess tasks ranging from attribute extraction and visual question answering to diagnostic reasoning and spatial localization~\cite{hao2026towards,jha2026dentiask,Fan_2026_CVPR}. Other efforts extend imaging coverage to multiple radiographic modalities and introduce broader cognitive task categories~\cite{wang2026oralmllm,hao2026oralomni}, while some incorporate patient complaints and case-related clinical information~\cite{he2026dental}. 
Recent resources also incorporate expert records and multimodal clinical data, provide fine-grained dental image annotations, or evaluate VLMs across multiple dental modalities and tasks~\cite{wang2025mmdental,li2026metadent,meng2025dentvlm}.
Despite this progress, evaluations often focus on predefined questions or task-specific outputs, providing limited insight into how individual capabilities contribute to integrated clinical assessments.

Beyond dentistry, medical VLM benchmarks have explored diverse imaging modalities, expert-level multimodal reasoning, and fine-grained visual evidence localization~\cite{hu2024omnimedvqa,zuo2025medxpertqa,nguyen2025localizing,zhou2026drvd,gong2026med}. Complementary clinical-case benchmarks also assess examination recommendation, diagnosis, and treatment planning using structured patient cases~\cite{qiu2025quantifying}. However, individual task scores characterize specific capabilities, whereas case-level scores reflect integrated clinical performance. These scores alone do not show how information associated with individual capabilities affects performance on composite clinical tasks. This relationship can be examined by evaluating models on the same cases with and without selected, clinically verified intermediate facts. Such paired comparisons quantify how different categories of intermediate information contribute to different aspects of composite task performance.

\begin{figure*}[t]
    \centering
    \includegraphics[width=\textwidth]{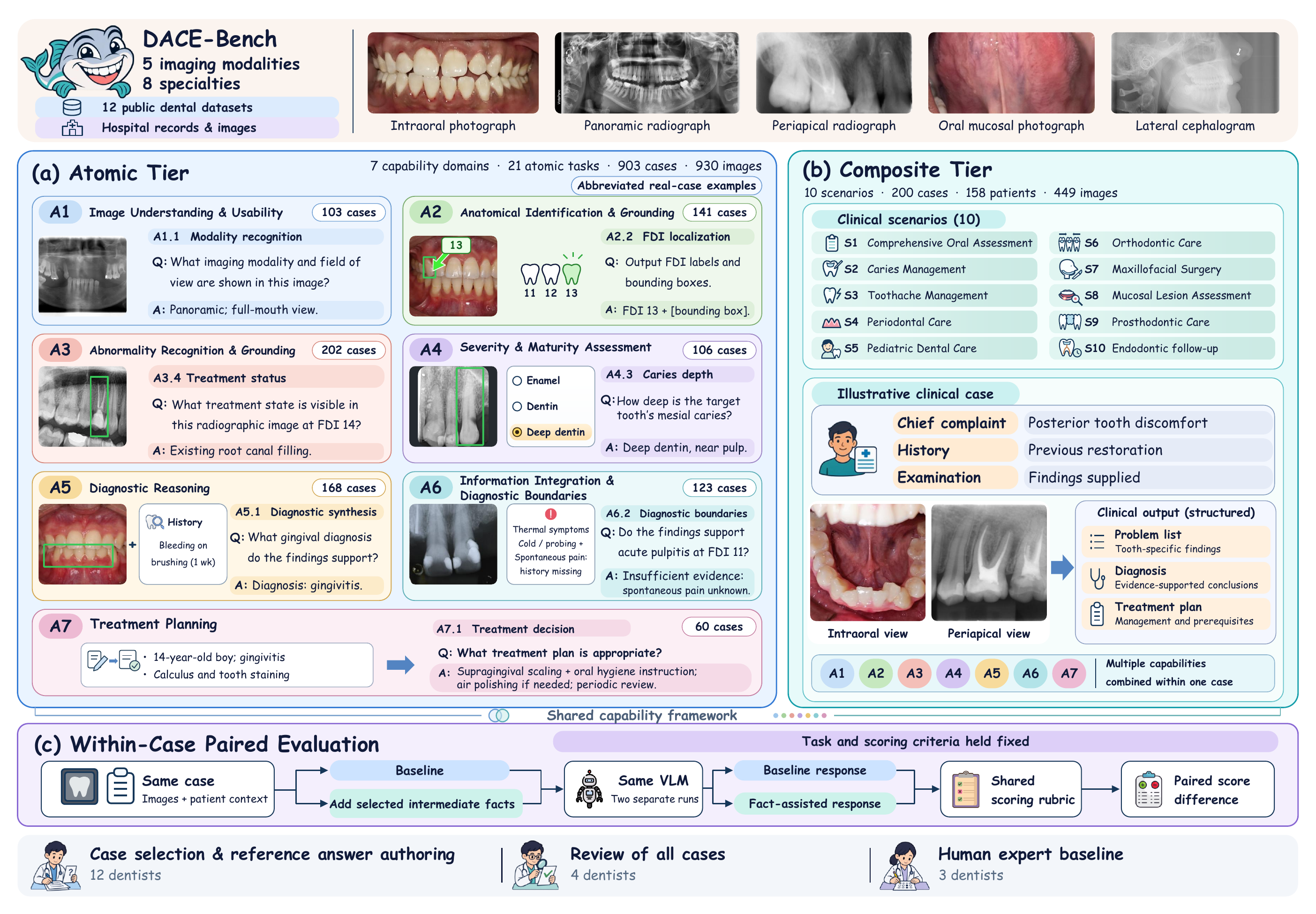}
    \vspace{-0.8cm}
    \caption{
        Overview of DACE-Bench.
    }
    \vspace{-0.5cm}
    \label{fig:dace_overview}
\end{figure*}

To address these limitations, we introduce DACE-Bench (\textbf{D}ental \textbf{A}tomic-to-\textbf{C}omposite \textbf{E}valuation), a benchmark that evaluates VLMs at both the atomic and composite tiers. The atomic tier covers seven capability domains and 21 atomic tasks for fine-grained assessment, while the composite tier comprises clinical cases requiring models to integrate patient records and medical images for clinical assessment and decision-making. The two tiers are connected through clinician-annotated intermediate facts. For each composite case, we compare model responses to the original input with responses to the same input supplemented by a specific intermediate fact, keeping the remaining input and evaluation criteria unchanged. This within-case paired protocol enables us to examine how additional clinical evidence relates to model performance. DACE-Bench contains 1,103 evaluation items, including 903 atomic cases from 12 public dental datasets and 200 composite cases derived from the records and imaging studies of 158 patients across ten clinical scenarios. It covers five imaging types and eight dental specialties, combining public images with hospital-based cases. Fig.~\ref{fig:dace_overview} illustrates the overall benchmark design and evaluation framework.

The construction of DACE-Bench involves a multi-stage process with contributions from dentists across diverse specialties. Twelve dentists participate in case selection, question formulation, and reference-answer annotation, while four additional dentists review all cases to ensure consistency among questions, clinical evidence, and reference answers. Three dentists complete assigned cases to establish a human expert baseline.

With the resulting benchmark, we evaluated 17 VLMs and found substantial gaps from human experts on both tiers. Atomic capabilities strongly correlate with corresponding composite outputs, while intermediate facts yield output-specific gains, with abnormality annotations improving GPT-6-Luna’s problem-list F1 by 13.68 points. Further experiments show that marking suspicious regions does not consistently improve performance. Anatomical misassignments and irrelevant outputs remain unresolved despite spatial guidance. Together, these findings connect atomic capabilities with composite performance and identify persistent challenges for VLMs in using clinical and visual evidence to produce anatomically accurate, relevant responses.

The main contributions can be summarized as follows:
\begin{itemize}
    \item We introduce DACE-Bench, a benchmark for VLMs in dentistry, spanning atomic capabilities and composite clinical tasks, with 903 atomic items across seven domains and 21 tasks, and 200 composite cases across ten clinical scenarios.
    
    \item We construct DACE-Bench with extensive involvement from 19 dentists in case authoring, review, and expert evaluation. Every case is authored and reviewed by dentists, who also provide human baseline responses.
    
    \item We design a within-case paired evaluation method that links atomic capabilities to composite tasks, enabling analysis of how guidance from clinician-annotated intermediate facts affects composite-task performance.
    
    \item We evaluate 17 VLMs on DACE-Bench and conduct additional experiments and analyses to characterize their performance and identify their limitations.
\end{itemize}
\vspace{-0.2cm}
\section{DACE-Bench}
\vspace{-0.1cm}
\subsection{Benchmark Overview}
DACE-Bench evaluates VLMs in dentistry through two complementary tiers: the atomic tier assesses individual clinical capabilities, while the composite tier examines their integration in complete clinical cases. As illustrated in Fig.~\ref{fig:dace_overview}, the benchmark draws on public dental datasets and hospital records with associated imaging studies, covering diverse clinical scenarios, modalities, and specialties. Dentists from multiple specialties contribute to benchmark construction, and human expert responses provide a reference baseline. A key feature is the inclusion of clinician-annotated intermediate facts in composite cases, linked to relevant atomic-tier capabilities. By comparing responses to the original case input and the same input supplemented with an intermediate fact, DACE-Bench investigates how individual atomic capabilities contribute to integrated performance in composite clinical tasks.

\begin{figure*}[!t]
    \centering
    \includegraphics[width=\textwidth]{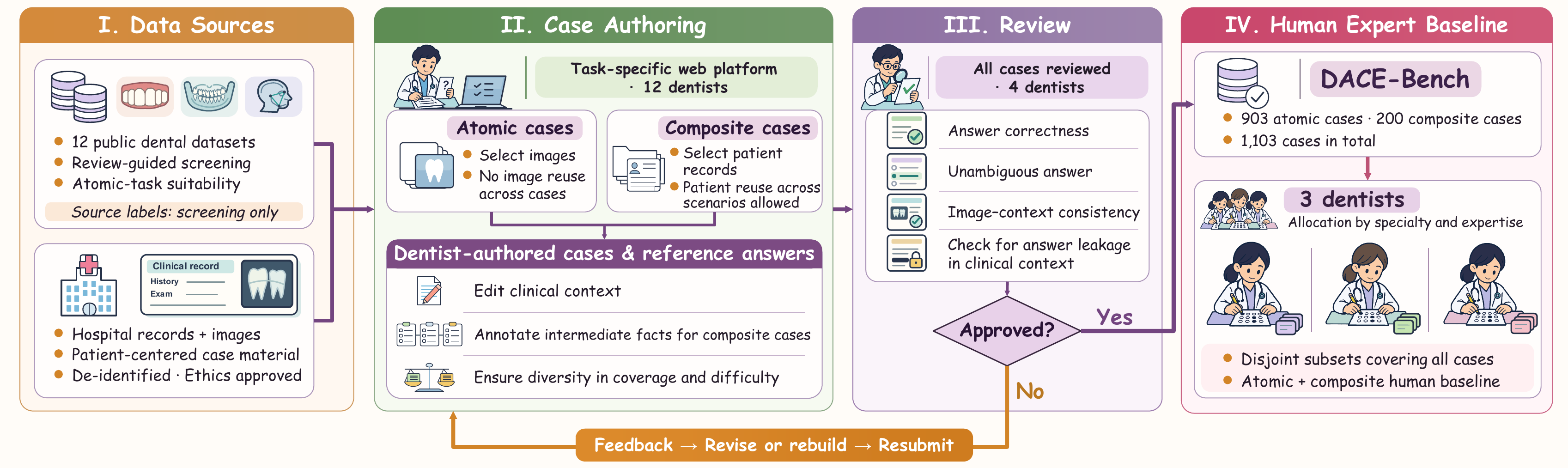}
    \vspace{-0.3cm}
    \caption{Construction pipeline of DACE-Bench.}
    \vspace{-0.5cm}
    \label{fig:dace_pipeline}
\end{figure*}

\vspace{-0.1cm}
\subsection{Task Design and Taxonomy}
\vspace{-0.1cm}
\textbf{Design Principles.} Developed through discussions with dental specialists at hospitals, DACE-Bench organizes capability domains around observable and evaluable clinical judgments and analytical activities that reflect the characteristics of dental practice. Task boundaries are explicitly defined by their assessment targets, available evidence, and expected outputs, distinguishing clinical capabilities from coverage dimensions such as disease types, specialties, and imaging modalities. An atomic capability may be assessed across different modalities or clinical scenarios, while a single composite case may involve multiple capabilities. Atomic tasks evaluate individual capabilities under clearly specified conditions, whereas composite tasks combine patient context and imaging evidence to assess how models coordinate multiple capabilities in clinical scenarios.

\noindent\textbf{Atomic Tasks.} Each atomic task represents an independently observable and evaluable clinical operation, with specified input conditions, assessment objectives, and output requirements. Task formats are tailored to clinical needs, encompassing point- and bounding-box localization, hierarchical list selection, and multi-image diagnosis and counting, alongside conventional multiple-choice and open-ended questions. DACE-Bench defines seven capability domains (A1--A7), comprising 21 atomic tasks. A1--A4 focus on input understanding and fine-grained visual assessment, while A5--A7 address diagnosis based on imaging and clinical evidence, information integration, and treatment planning. The seven domains are defined as follows:

\begin{itemize}
    \item A1 (Image Understanding \& Usability): Identifying imaging modalities and views, assessing image coverage and quality, and determining whether an input is suitable for a specified task.
    \item A2 (Anatomical Identification \& Grounding): Recognizing the dentition, tooth status, and relevant anatomical structures, and establishing correspondences between image content and specific teeth or anatomical locations.
    \item A3 (Abnormality Recognition \& Grounding): Identifying abnormalities and prior treatment status in images, and accurately associating these findings with the corresponding teeth or anatomical regions.
    \item A4 (Severity \& Maturity Assessment): Assessing disease severity or developmental stages based on imaging evidence and specified evaluation criteria.
    \item A5 (Diagnostic Reasoning): Formulating diagnoses by integrating imaging findings and clinical information, synthesizing diagnostic evidence across images or modalities, and distinguishing among candidate diagnoses.
    \item A6 (Information Integration \& Diagnostic Boundaries): Establishing correspondences between entities across images, determining the diagnostic conclusions supported by the available evidence, and identifying additional information needed to achieve the diagnostic objective.
    \item A7 (Treatment Planning): Developing appropriate treatment plans based on the given diagnosis, patient context, and relevant examination findings.
\end{itemize}
\vspace{-0.15cm}
\noindent\textbf{Composite Tasks.} Composite tasks cover ten clinical scenarios, each combining patient information with relevant imaging evidence. Models generate scenario-specific problem lists, diagnostic conclusions, or treatment recommendations. They must identify case-level problems, associate findings with the corresponding teeth, integrate multiple sources of evidence, and maintain consistency between diagnoses and proposed management. Each scenario involves a different combination of capabilities according to its clinical objectives and evidence requirements; individual cases need not cover all atomic capability domains. Scenario definitions and their mappings to atomic capability domains are presented in Table~\ref{tab:scenario_capabilities}.
\begin{table}[h]
    \centering
    \vspace{-0.3cm}
    \caption{Atomic capabilities for each composite scenario.}
    \vspace{-0.2cm}
    \label{tab:scenario_capabilities}
    \small
    \setlength{\tabcolsep}{7pt}
    \renewcommand{\arraystretch}{1}
    \begin{tabular}{@{}p{0.6\linewidth}l@{}}
        \toprule
        \textbf{Clinical Scenario} & \textbf{Atomic Capabilities} \\
        \midrule
        \textbf{S1} Comprehensive Oral Assessment
            & A1--A3, A5, A6 \\
        \textbf{S2} Caries Management
            & A1--A4, A7 \\
        \textbf{S3} Toothache Management
            & A1--A3, A5--A7 \\
        \textbf{S4} Periodontal Care
            & A1--A7 \\
        \textbf{S5} Pediatric Dental Care
            & A1--A3, A5--A7 \\
        \textbf{S6} Orthodontic Care
            & A1--A5, A7 \\
        \textbf{S7} Maxillofacial Surgery
            & A1, A3, A5--A7 \\
        \textbf{S8} Mucosal Lesion Assessment
            & A1, A3, A5, A6 \\
        \textbf{S9} Prosthodontic Care
            & A1--A3, A5--A7 \\
        \textbf{S10} Endodontic Follow-up
            & A1--A3, A5--A7 \\
        \bottomrule
    \end{tabular}
    \vspace{-0.5cm}
\end{table}

\noindent\textbf{Within-case Paired Evaluation.} Based on the mappings between capability domains and clinical scenarios in Table~\ref{tab:scenario_capabilities}, dentists annotate intermediate facts for composite cases, each linked to relevant atomic capability domains. For paired evaluation, specific intermediate facts are added to the original case inputs while keeping the model, task requirements, and evaluation criteria unchanged. Comparing performance with and without these intermediate facts reveals their impact on composite-task performance and helps clarify the relationship between atomic capabilities and composite clinical tasks.

\vspace{-0.1cm}
\subsection{Construction Pipeline}
Fig.~\ref{fig:dace_pipeline} provides an overview of the case construction process, which consists of four modules: data sources, case authoring, expert review, and human expert baseline.

\noindent\textbf{I. Data Sources.} Atomic tasks are constructed from public dental imaging datasets. Following the data retrieval and screening methodology of existing work~\cite{hao2025characteristics} on dental and maxillofacial imaging datasets, we select 12 datasets based on the imaging content, modalities, and annotation suitability required by the atomic tasks~\cite{FaizanAhmed_2025_IntraoralCaries,Hamamci_2023_DENTEX,Costa_2024_InReDD,Zhang_2023_ChildrenDental,Khalid_2025_Aariz,FretesLopez_2024_PeriapicalLesions,Rasnayaka_2025_DenPAR,MadanKumar_2026_SMARTOM,Wang_2025_STSTooth,Liu_2025_FDTooth,Xia_2026_BRAR,lv2026benchmark}. All composite tasks are drawn from hospital data, with each case comprising an individual patient's medical records and associated imaging studies. All hospital data are de-identified and used with ethical approval.

\noindent\textbf{II. Case Authoring.} We developed a web-based platform for case construction and review, involving 12 dentists from eight dental specialties. For atomic tasks, original dataset annotations are used only for image retrieval and preliminary screening. Dentists select cases to ensure diversity in data sources, imaging modalities, disease types, clinical specialties, and task difficulties, while each image is used in only one atomic case to minimize reuse. For composite tasks, records from the same patient may support different clinical scenarios, with patient information and imaging studies selected according to each scenario's objectives.

Dentists then manually annotate reference answers based on each case's requirements and available evidence; original annotations and hospital records are not used as evaluation ground truth. For A5 and A6 atomic cases, the clinical context is modified or formulated based on the images. For composite cases, medical records are edited to retain relevant facts without disclosing findings that models are expected to identify from images. Dentists also annotate intermediate facts covering image-to-dentition correspondences, imaging findings, and diagnostic information for subsequent within-case paired evaluation.

\noindent\textbf{III. Review.} Four dentists review all cases for reference-answer correctness and uniqueness, consistency between patient information and imaging findings, and potential textual disclosure of image-based findings. Cases failing these criteria are returned to their original authors for revision or replacement before resubmission. This iterative review process ensures consistency among case inputs, response requirements, and reference answers.

\noindent\textbf{IV. Human Expert Baseline.} Three dentists complete assigned cases according to their clinical specialties and expertise. Their assignments are non-overlapping and collectively cover all atomic and composite tasks. We aggregate their responses to establish a benchmark-wide human expert baseline for comparison across capability categories and clinical scenarios.

\begin{figure*}[t]
  \centering

  \begin{minipage}[c]{0.40\textwidth}
    \centering
    \begin{subfigure}{\linewidth}
      \includegraphics[width=\linewidth]{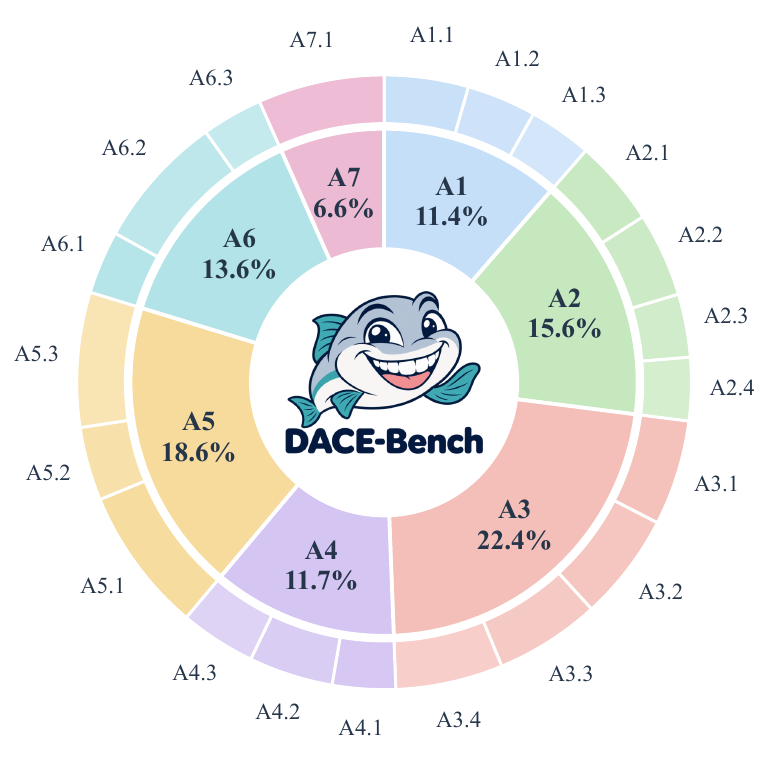}
      \caption{}
      \label{fig:panel_a}
    \end{subfigure}
  \end{minipage}\hfill
  \begin{minipage}[c]{0.58\textwidth}
    \centering

    \begin{subfigure}{0.46\linewidth}
      \includegraphics[width=\linewidth]{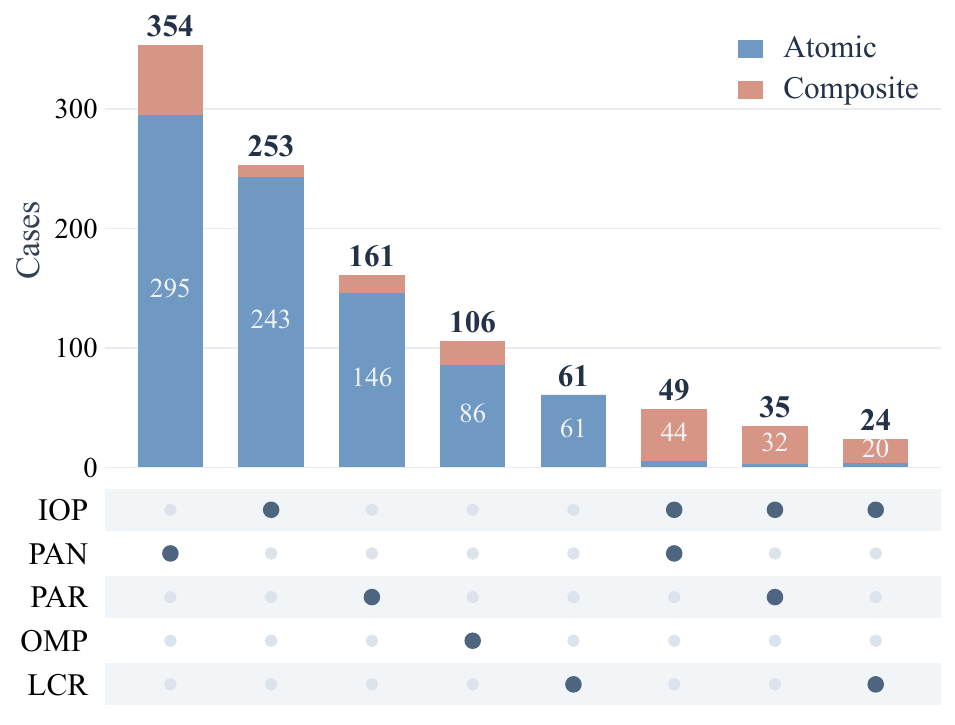}
      \caption{}
      \label{fig:panel_b}
    \end{subfigure}\hfill
    \begin{subfigure}{0.46\linewidth}
      \includegraphics[width=\linewidth]{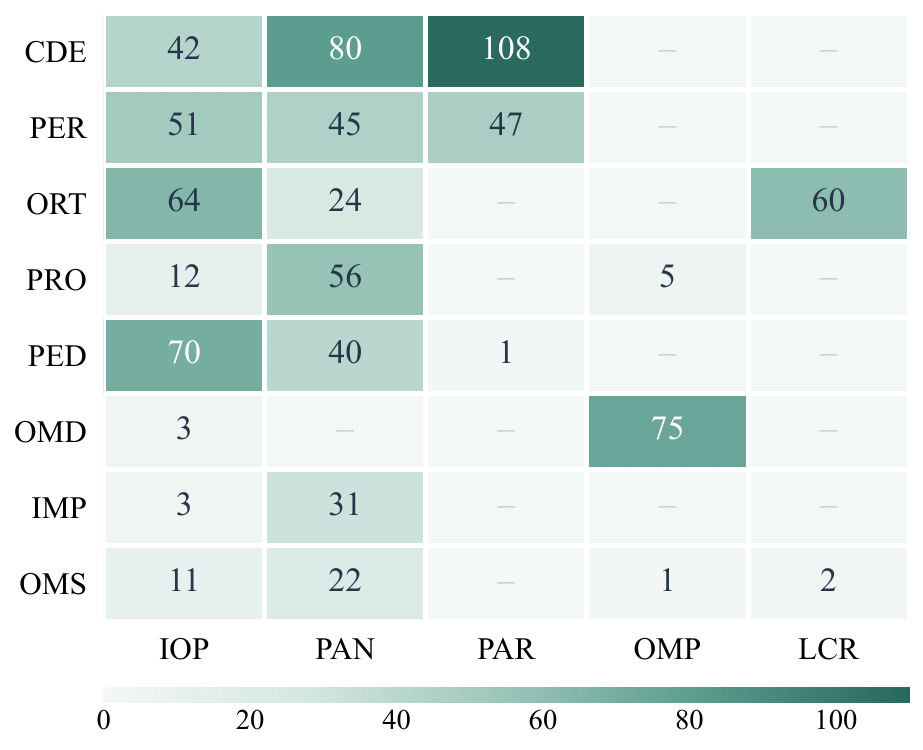}
      \caption{}
      \label{fig:panel_c}
    \end{subfigure}

    \vspace{0.6em}

    \begin{subfigure}{0.46\linewidth}
      \includegraphics[width=\linewidth]{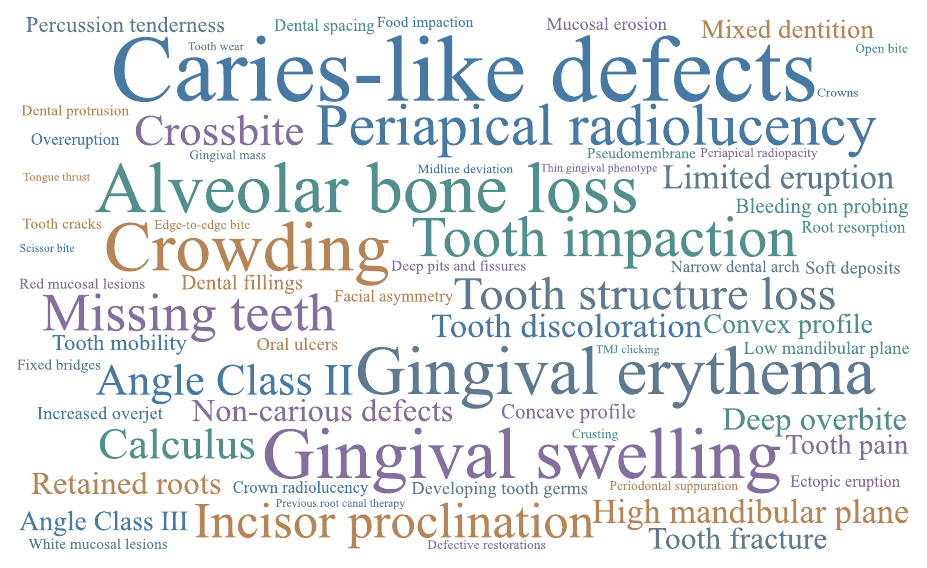}
      \caption{}
      \label{fig:panel_d}
    \end{subfigure}\hfill
    \begin{subfigure}{0.46\linewidth}
      \includegraphics[width=\linewidth]{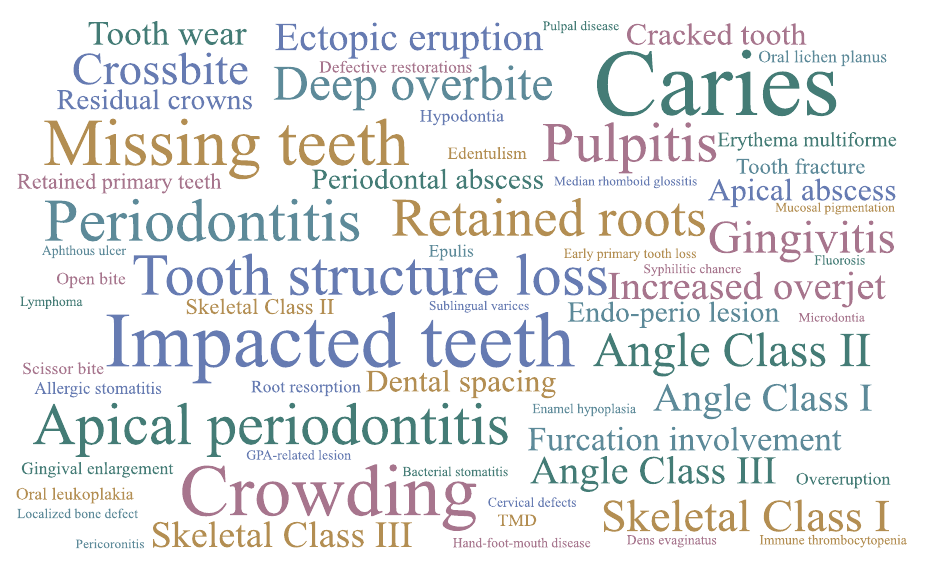}
      \caption{}
      \label{fig:panel_e}
    \end{subfigure}

  \end{minipage}
  \vspace{-0.3cm}
  \caption{Statistics of DACE-Bench.
    (a) Distribution of atomic cases across seven capability domains (inner ring) and 21 tasks (outer ring).
    (b)  Case counts by imaging combination in the atomic and composite tiers.
    (c) Case coverage by dental specialty and imaging modality.
    (d) Word cloud of clinical findings.
    (e) Word cloud of diagnostic categories.
    Imaging abbreviations: IOP, intraoral photograph; PAN, panoramic radiograph; PAR, periapical radiograph; OMP, oral mucosal photograph; LCR, lateral cephalometric radiograph.
    Specialties: CDE, conservative dentistry and endodontics; PER, periodontology; ORT, orthodontics; PRO, prosthodontics; PED, pediatric dentistry; OMD, oral mucosal diseases; IMP, implantology; OMS, oral and maxillofacial surgery.}
  \vspace{-0.5cm}
  \label{fig:dace_stats}
\end{figure*}

\subsection{Data Statistics and Analysis}
DACE-Bench contains 1,103 cases, including 903 atomic cases and 200 composite cases. The atomic tier is constructed from 12 public datasets, covering seven capability domains and 21 tasks, with a total of 930 images. The composite tier is derived from the medical records and associated imaging studies of 158 patients, comprising 200 cases across 10 clinical scenarios, with 20 cases per scenario and 449 images in total. Fig.~\ref{fig:dace_stats} summarizes the dataset composition and statistics of the two tiers. Overall, the benchmark covers five imaging types: intraoral photographs, panoramic radiographs, periapical radiographs, oral mucosal photographs, and lateral cephalometric radiographs. It also spans eight dental specialties, including orthodontics, prosthodontics, and periodontology. Together, these dimensions provide complementary evaluation settings, allowing DACE-Bench to assess both fine-grained clinical capabilities and integrated case-level performance.

\section{Experiments}
\begin{table*}[htbp]
    \centering
    \caption{Scores of VLMs and human expert baseline on the benchmark. All scores are reported on a 0--100 scale. P, D, and T denote problem list, diagnosis, and treatment plan. \textbf{Bold} and \underline{underlined} values indicate the best and second-best results among the evaluated VLMs respectively.}
    \vspace{-0.3cm}
    \label{tab:dace_main_results}
    \setlength{\tabcolsep}{3pt}
    \renewcommand{\arraystretch}{1.18}
    \resizebox{0.96\textwidth}{!}{%
    \begin{tabular}{@{}c l *{12}{c}@{}}
        \toprule
        & & \multicolumn{8}{c}{Atomic Tier}
        & \multicolumn{4}{c}{Composite Tier} \\
        \cmidrule(lr){3-10}
        \cmidrule(lr){11-14}
        & Model & A1 & A2 & A3 & A4 & A5 & A6 & A7
        & Avg.
        & P
        & D
        & T
        & Overall \\
        \midrule

        \multirow{4}{*}{\rotatebox{90}{\begin{tabular}{@{}c@{}}\textit{Closed-source}\\[1pt]\textit{Models}\end{tabular}}}
        & GPT-6-Sol~\cite{openai2026gpt6soluna}
        & 77.19 & \textbf{66.63} & \underline{51.71} & 30.19 & 58.62 & 58.10 & \textbf{82.65}
        & \underline{58.63} & \underline{35.63} & 26.14 & 63.75 & \underline{40.22} \\
        & GPT-6-Luna~\cite{openai2026gpt6soluna}
        & 71.36 & 48.82 & 33.89 & 24.53 & 56.03 & 46.95 & 81.19
        & 48.44 & 31.02 & 22.86 & 59.38 & 36.29 \\
        & Claude-Sonnet-5.5~\cite{anthropic2026claudesonnet55}
        & 67.96 & 39.16 & 33.32 & 19.81 & 53.99 & 56.10 & 68.46
        & 45.88 & 26.30 & 20.16 & 59.38 & 33.42 \\
        & Gemini-3.8-Flash~\cite{google2026gemini38flash}
        & \textbf{79.61} & \underline{61.82} & \textbf{52.27} & \underline{32.08} & \underline{63.09} & 58.57 & 70.33
        & 58.58 & \textbf{36.59} & \textbf{36.41} & 60.83 & \textbf{43.10} \\
        \midrule

        \multirow{7}{*}{\rotatebox{90}{\begin{tabular}{@{}c@{}}\textit{Open-source}\\[1pt]\textit{Models}\end{tabular}}}
        & Qwen3.8-Max~\cite{qwen3.8}
        & \underline{77.67} & 56.71 & 49.66 & \textbf{36.79} & \textbf{63.99} & \textbf{66.09} & 75.69
        & \textbf{59.08} & 34.62 & 27.86 & \underline{64.17} & 40.12 \\
        & Qwen3.8-27B~\cite{qwen3.8}
        & 65.53 & 40.99 & 29.86 & 25.47 & 51.19 & \underline{61.28} & 70.56
        & 46.10 & 30.62 & \underline{28.03} & 54.58 & 36.30 \\
        & Qwen3.5-9B~\cite{qwen3.5}
        & 60.68 & 36.51 & 28.14 & 21.70 & 48.93 & 57.93 & 63.10
        & 42.65 & 25.32 & 21.16 & 42.92 & 28.86 \\
        & Qwen3.5-4B~\cite{qwen3.5}
        & 54.37 & 31.26 & 23.19 & 25.47 & 43.88 & 50.65 & 60.90
        & 38.37 & 20.71 & 18.22 & 38.54 & 24.87 \\
        & DeepSeek-V4.1-Flash-1017~\cite{xu2026deepseek}
        & 71.85 & 50.63 & 40.11 & 24.53 & 58.11 & 58.06 & 77.13
        & 51.80 & 33.65 & 26.57 & 61.88 & 39.22 \\
        & GLM-5.3-Flash~\cite{glm5team2026glm5vibecodingagentic}
        & 69.90 & 53.58 & 45.64 & 26.42 & 61.58 & 54.84 & 77.81
        & 53.72 & 34.05 & 23.51 & \textbf{65.83} & 38.95 \\
        & MiniMax-M3~\cite{lai2026minimaxsparseattention}
        & 71.36 & 49.16 & 37.08 & 24.53 & 58.46 & 57.69 & \underline{81.96}
        & 51.17 & 34.52 & 21.72 & 58.33 & 36.49 \\
        \midrule

        \multirow{6}{*}{\rotatebox{90}{\begin{tabular}{@{}c@{}}\textit{Medical}\\[1pt]\textit{Models}\end{tabular}}}
        & MedGemma-27B-it~\cite{sellergren2025medgemma}
        & 40.78 & 36.32 & 15.73 & 20.75 & 46.77 & 43.97 & 45.54
        & 34.00 & 20.22 & 13.51 & 38.75 & 22.67 \\
        & MedGemma-1.5-4B-it~\cite{sellergren2026medgemma}
        & 33.98 & 25.30 & 8.93 & 25.47 & 30.43 & 36.38 & 25.25
        & 25.11 & 9.21 & 7.53 & 20.21 & 11.30 \\
        & Lingshu-7B~\cite{xu2026lingshu}
        & 51.94 & 33.86 & 20.72 & 25.47 & 34.67 & 44.00 & 43.50
        & 34.17 & 17.45 & 11.14 & 34.18 & 19.30 \\
        & HuatuoGPT-3-9B~\cite{chen2026huatuogpt}
        & 64.08 & 41.93 & 30.82 & 16.04 & 44.07 & 50.47 & 64.21
        & 41.97 & 24.76 & 17.35 & 42.92 & 27.24 \\
        & MedVLM-R1~\cite{pan2026medvlmr1}
        & 43.69 & 19.18 & 10.96 & 23.59 & 23.95 & 23.10 & 30.71
        & 22.84 & 3.93 & 3.64 & 18.95 & 7.86 \\
        & DentVLM~\cite{meng2025dentvlm}
        & 16.99 & 7.06 & 5.04 & 17.93 & 6.01 & 8.50 & 30.17
        & 10.55 & 0.00 & 0.71 & 0.68 & 0.42 \\
        \midrule


        & \emph{Human Expert Baseline}
        & 82.04 & 81.08 & 54.57 & 63.21 & 69.20 & 79.71 & 44.20
        & 68.31 & 59.43 & 52.32 & 72.50 & 61.16 \\
        \bottomrule
    \end{tabular}%
    }
    \vspace{-0.5cm}
\end{table*}

\subsection{Experimental Setup}
\noindent\textbf{Evaluated Models.} We evaluate 17 VLMs on DACE-Bench, including four closed-source  models~\cite{openai2026gpt6soluna,anthropic2026claudesonnet55,google2026gemini38flash}, seven open-source models~\cite{qwen3.8,qwen3.5,xu2026deepseek,glm5team2026glm5vibecodingagentic,lai2026minimaxsparseattention}, and six medical-domain models~\cite{sellergren2025medgemma,sellergren2026medgemma,xu2026lingshu,chen2026huatuogpt,pan2026medvlmr1,meng2025dentvlm}. Eight models are accessed through APIs, while nine are deployed locally using vLLM~\cite{kwon2023efficient}. The complete list of evaluated models is provided in Table~\ref{tab:dace_main_results}.

\noindent\textbf{Evaluation Protocol.} For atomic tasks, we use task-specific prompts and structured outputs, with metrics selected by task type, including accuracy, F1 score, mean Intersection over Union (mIoU), and keypoint localization scores based on normalized Euclidean distance. Open-ended outputs, such as diagnostic reasoning and treatment plans, are evaluated by GPT-6-Luna against dentist-provided reference answers and predefined scoring rubrics. We report scores for all seven capability domains (A1--A7) and compute the overall atomic score as a weighted average based on the number of cases in each category.

For composite tasks, each model generates a problem list, a diagnosis, and a treatment plan from the patient information and imaging evidence\footnote{Treatment plans are not evaluated in scenarios S1 and S8, where they are not defined.}. Problem lists and diagnoses are evaluated by F1 scores. Reference answers and model predictions are represented as scoring units, each comprising a tooth or anatomical region paired with a finding or diagnosis. GPT-6-Luna matches predicted units to reference units based on agreement in anatomical location, clinical content, and applicable severity or diagnostic certainty. After programmatic validation and deduplication, matched units are counted as true positives, unmatched predictions as false positives, and unmatched reference units as false negatives. Precision and recall are computed from these counts, with their harmonic mean yielding the F1 score. For treatment plans, GPT-6-Luna assigns an integer score from 0 to 3 according to the correctness and completeness of the proposed treatment direction, the key steps, and the required prerequisites, and normalizes it to [0,1] for comparability. Each component score is averaged over its applicable cases. The overall composite score is calculated by first taking the unweighted mean of applicable component scores for each case and then averaging these case-level scores across all cases.

\subsection{Main Results}
\vspace{-0.2cm}
As shown in Table~\ref{tab:dace_main_results}, all models fall below the expert baseline on both tiers. Qwen3.8-Max leads on atomic tasks with 59.08, followed by GPT-6-Sol (58.63) and Gemini-3.8-Flash (58.58), but still falls 9.23 points short of the expert baseline. On composite tasks, Gemini-3.8-Flash ranks first with 43.10, followed by GPT-6-Sol (40.22) and Qwen3.8-Max (40.12), trailing the expert baseline (61.16) by 18.06 points. Performance varies considerably across model groups. On atomic tasks, mean scores are 52.88 for closed-source models, 48.98 for open-source models, and 28.11 for medical VLMs. Composite scores are 38.26, 34.97, and 14.80, respectively. HuatuoGPT-3-9B is the strongest medical VLM (41.97 and 27.24), while DentVLM scores only 10.55 and 0.42. These results suggest that domain adaptation does not necessarily translate into stronger performance across diverse dental tasks. Differences in underlying model capacity, coverage of training tasks, and adaptability to input–output formats may also contribute.

Across atomic domains, Severity and Maturity Assessment (A4) has the largest gap among A1--A6: the best model scores 36.79 versus 63.21 for experts, a 26.42-point difference. Anatomical Identification and Grounding (A2) and Information Integration and Diagnostic Boundaries (A6) also show substantial gaps of 14.45 and 13.62 points. Precise anatomical correspondence, fine-grained severity assessment, and judgments about diagnostic sufficiency therefore remain challenging.

On composite tasks, Gemini-3.8-Flash achieves the highest problem list and diagnosis scores (36.59 and 36.41), while GLM-5.3-Flash leads in treatment plan (65.83). The corresponding expert--model gaps are 22.84, 15.91, and 6.67 points. The largest gap occurs in problem list, where models must identify multiple findings and associate each with the correct tooth or anatomical region. Therefore, models remain limited in comprehensive finding identification and accurate localization.

Atomic and composite evaluations provide complementary views of model performance, with differences in model rankings across the two tiers. Qwen3.8-Max leads overall atomic performance but ranks third on composite tasks, with a diagnosis score of 27.86 versus 36.41 for Gemini-3.8-Flash. In A7, GPT-6-Sol scores 82.65, exceeding the expert score of 44.20, while the best composite treatment plan score remains below the expert baseline. The two settings differ: A7 provides abnormalities and diagnosis, whereas composite treatment planning also depends on prior finding identification and diagnosis. Inspection of expert answers in A7 suggests that some responses prioritize concise treatment recommendations without explicitly documenting all supporting measures assessed by the rubric, such as routine follow-up and oral hygiene instruction. This response style partly explains the lower expert score in A7. Together, the two tiers offer complementary views of model capabilities and motivate within-case paired evaluation.
\vspace{-0.2cm}
\section{Further Analysis}
\vspace{-0.1cm}
\subsection{Atomic-to-Composite Association}\label{sec:atomic_composite}

\begin{figure}[h]
\vspace{-0.3cm}
  \centering
  \begin{subfigure}[t]{0.495\linewidth}
    \centering
    \includegraphics[width=\linewidth]{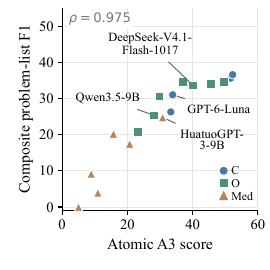}
    \vspace{-0.5cm}
    \caption{}
    \label{fig:relation_a3}
  \end{subfigure}\hspace{0.01\linewidth}%
  \begin{subfigure}[t]{0.495\linewidth}
    \centering
    \includegraphics[width=\linewidth]{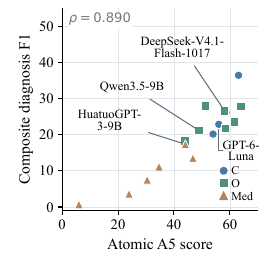}
    \vspace{-0.5cm}
    \caption{}
    \label{fig:relation_a5}
  \end{subfigure}
  \vspace{-0.2cm}
  \caption{Associations between atomic and composite performance across 17 VLMs. (a) A3 scores versus problem-list F1. (b) A5 scores versus diagnosis F1. C: closed-source; O: open-source; Med: medical models.}
  \label{fig:relation}
  \vspace{-0.3cm}
\end{figure}

Atomic capabilities closely track their corresponding composite outputs across models (Fig.~\ref{fig:relation}). Atomic A3 scores correlate strongly with composite problem-list F1 (Spearman's $\rho=0.975$), while A5 scores correlate with composite diagnosis F1 ($\rho=0.890$). Models that better recognize abnormalities and formulate diagnoses in atomic tasks also perform better when these abilities must be integrated into a complete clinical response. This cross-model alignment motivates within-case paired evaluation to examine how intermediate information changes composite performance.

We compare baseline and assisted responses on the same cases using DeepSeek-V4.1-Flash-1017, GPT-6-Luna, Qwen3.5-9B, and HuatuoGPT-3-9B. Four assistance conditions are evaluated independently: A1+A2, A3, A4, and A5+A6. A1 and A2 are grouped as initial image descriptions covering image characteristics and anatomical organization; A5 and A6 are grouped as diagnostic interpretation and evidence sufficiency. A3 findings, A4 severity or stage assessments, A5 diagnoses, and A6 evidence-sufficiency judgments are all provided without tooth or region assignments. Models receive these intermediate facts but must still associate them with the corresponding anatomical locations. Each condition is compared with its baseline on an identical case subset: 200 cases for A1+A2 and A3, 55 for A4, and 180 for A5+A6.

\begin{figure*}[!t]
  \centering
  \includegraphics[width=0.92\textwidth]{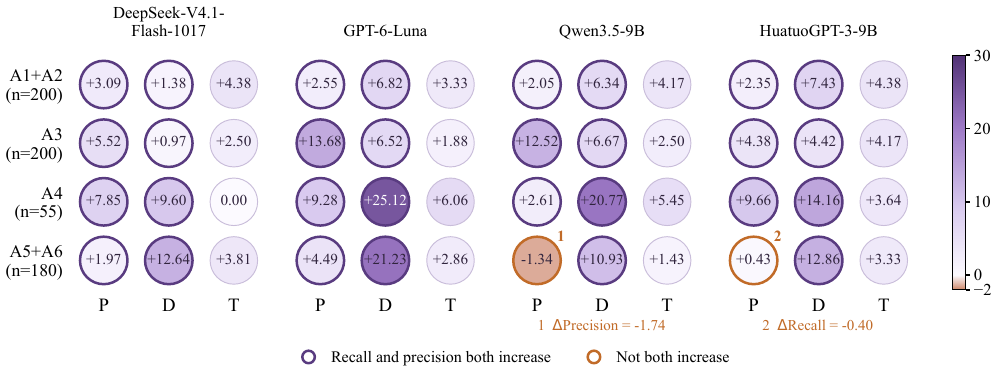}
  \vspace{-0.3cm}
  \caption{Effects of clinician-provided intermediate facts on composite performance. Cells report score changes from the baseline on the same cases. P, D, and T denote problem list, diagnosis, and treatment plan, respectively; $n$ denotes the number of cases.}
  \label{fig:evidence_gain}
  \vspace{-0.6cm}
\end{figure*}

The paired results reveal distinct contributions from different intermediate information (Fig.~\ref{fig:evidence_gain}). Providing location-free A3 findings increases problem-list F1 by 13.68 points for GPT-6-Luna and 12.52 points for Qwen3.5-9B. A4 assistance yields particularly large diagnostic gains, raising diagnosis F1 by 25.12 and 20.77 points for these models, respectively. A5+A6 improves diagnosis F1 in all four models, with gains of 21.23 points for GPT-6-Luna and 12.86 points for HuatuoGPT-3-9B. Treatment gains are generally smaller, indicating that additional diagnostic information does not translate into equally large improvements in downstream planning.

These gains generally improve coverage and precision together. Across the 16 model--condition comparisons, both mean recall and precision increase in all 16 diagnosis comparisons and 14 problem-list comparisons. The two exceptions occur under A5+A6: Qwen3.5-9B loses 1.74 points in problem-list precision, while HuatuoGPT-3-9B loses 0.40 points in problem-list recall. These paired comparisons quantify how information associated with different atomic capabilities improves specific clinical outputs. Together with the cross-model correlations, they connect the two benchmark tiers by showing how atomic performance relates to composite performance and which intermediate facts improve different aspects of composite tasks.

\subsection{Visual Evidence and Regional Guidance}

We investigate the contribution of visual evidence using four models on 40 cases from scenarios S2 and S3. To isolate the effect of visual input, we establish three conditions with identical clinical context and location-free A3 findings: text-only (T), which excludes images; visual (V), which includes the original images; and box-guided (B), which uses images with dentist-annotated bounding boxes. Comparisons across conditions assess the additional contribution of visual evidence. Table~\ref{tab:visual_evidence} reports the problem-list F1 scores.

\begin{table}[!h]
\centering
\vspace{-0.2cm}
\caption{Problem-list score on 40 cases from S2 and S3. T: no image; V: original image; B: dentist-boxed image.}
\label{tab:visual_evidence}
\setlength{\tabcolsep}{3pt}
\renewcommand{\arraystretch}{1.12}
\scriptsize
\begin{tabular}{lccc}
\toprule
Model & T & V ($\Delta$T) & B ($\Delta$V) \\
\midrule
DeepSeek
& 56.78
& \textbf{65.25}\,($\uparrow 8.47$)
& 63.17\,($\downarrow 2.08$) \\

GPT-6-Luna
& 47.61
& 64.25\,($\uparrow 16.64$)
& \textbf{68.69}\,($\uparrow 4.44$) \\

HuatuoGPT-3-9B
& 45.49
& \textbf{47.92}\,($\uparrow 2.44$)
& 46.22\,($\downarrow 1.70$) \\

Qwen3.5-9B
& 55.02
& \textbf{59.30}\,($\uparrow 4.28$)
& 56.27\,($\downarrow 3.03$) \\
\midrule
Mean
& 51.22
& \textbf{59.18}\,($\uparrow 7.96$)
& 58.59\,($\downarrow 0.59$) \\
\bottomrule
\end{tabular}
\vspace{-0.2cm}
\end{table}

Mean F1 increases from 51.22 to 59.18 with original images. Precision rises from 43.51 to 53.04, whereas recall increases from 75.83 to 78.13. Meanwhile, the mean number of predicted finding units decreases from 3.42 to 2.85. The larger improvement in precision, together with fewer predictions, suggests that the main benefit of visual evidence lies in reducing unmatched findings rather than increasing the coverage of reported findings.

We inspected each model response and classified their errors into four types: anatomical misassignments, finding-content errors, omissions, and extra-reference additions. Aggregated across all responses from the four models, the respective error counts change from 3 to 9, 2 to 3, 21 to 16, and 92 to 91 when moving from V to B. Two responses switch from omission to misassignment rather than becoming correct. Thus, fewer omissions do not translate into higher mean F1, which changes from 59.18 to 58.59.

\begin{figure}[!h]
    \centering
    \vspace{-0.4cm}
    \includegraphics[width=\linewidth]{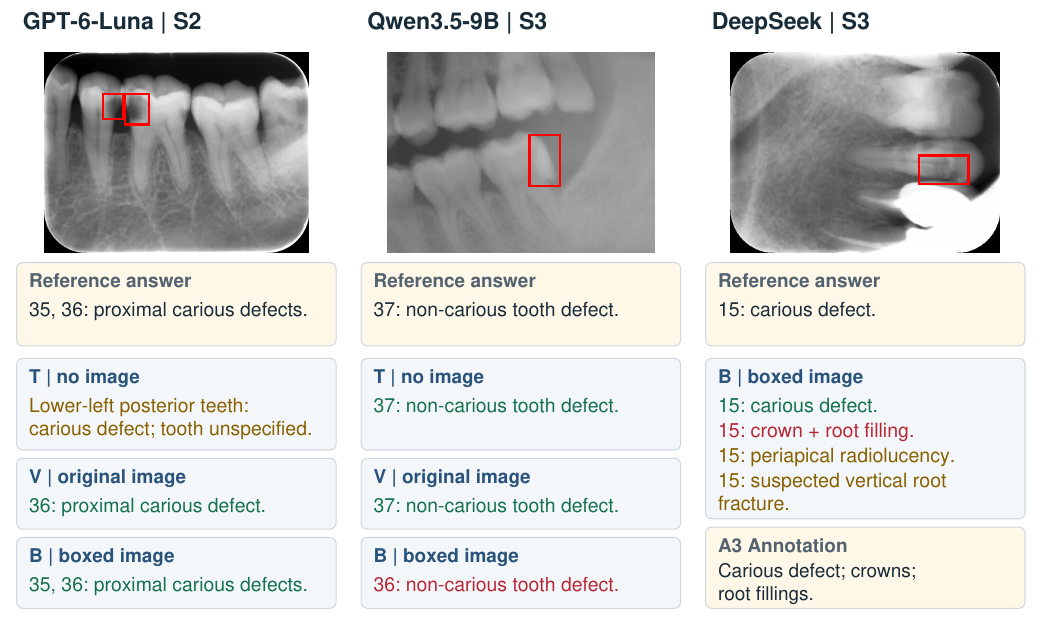}
    \vspace{-0.5cm}
    \caption{Case studies of visual evidence and regional guidance.}
    \label{fig:case_study}
    \vspace{-0.5cm}
\end{figure}

Fig.~\ref{fig:case_study} illustrates successful localization, anatomical misassignment, and irrelevant reporting. In S2, GPT-6-Luna progresses from an unspecified carious defect under T to identifying tooth 36 under V, and correctly reports both teeth 35 and 36 under B. In S3, Qwen3.5-9B identifies the non-carious defect on tooth 37 under T and V but shifts it to tooth 36 after boxing. DeepSeek correctly reports the carious defect on tooth 15, yet adds periapical radiolucency and a suspected vertical root fracture, while also assigning crown restoration and root filling to that tooth. These examples show that regional guidance can improve target coverage but does not reliably establish anatomical correspondences or constrain irrelevant dental claims. Converting visual cues and clinical context into anatomically accurate, evidence-faithful descriptions remains a central challenge for dental VLMs.


\subsection{Reliability of the LLM Judge}
To test whether LLM-based scoring agrees with expert judgment, we compare the judge with two dentists on 100 sampled responses. The judge is used only for open-ended answers that exact matching cannot score, namely A5.2, A6.2, and A7.1, and for all composite tasks. We therefore sample 20 responses per atomic subtask and four per composite scenario. Scores are normalized to 0–100, and agreement is measured with Pearson correlation, Spearman rank correlation, and mean absolute error (MAE).

As shown in Table~\ref{tab:agreement}, GPT-6-Luna achieves strong overall correlations with dentist ratings, while its MAEs are comparable in magnitude to the disagreement between the two dentists. These results support GPT-6-Luna as a reliable evaluator for DACE-Bench under the specified scoring protocol.

\begin{table}[ht]
\centering
\small
\vspace{-0.2cm}
\caption{Reliability of LLM-based evaluation.}
\vspace{-0.2cm}
\begin{tabular}{@{}lccc@{}}
\toprule
Comparison & Pearson $r$ & Spearman $\rho$ & MAE \\
\midrule
GPT-6-Luna -- dentist 1   & 0.866 & 0.830 & 7.10 \\
GPT-6-Luna -- dentist 2   & 0.864 & 0.847 & 7.39 \\
dentist 1 -- dentist 2 & 0.815 & 0.807 & 7.96 \\
\bottomrule
\end{tabular}
\label{tab:agreement}
\vspace{-0.5cm}
\end{table}
\vspace{-0.1cm}
\section{Conclusion}
\vspace{-0.1cm}
We introduced DACE-Bench, a dentist-authored benchmark for evaluating vision-language models from atomic capabilities to composite clinical tasks. By combining fine-grained capability assessment, diverse clinical scenarios, and within-case comparisons using clinician-annotated intermediate facts, DACE-Bench provides a framework for examining both model performance and the use of clinical evidence. Evaluation of 17 VLMs reveals persistent gaps from human experts and strong associations between atomic and composite performance. Intermediate facts yield output-specific gains, while visual guidance leaves anatomical misassignments and irrelevant reporting unresolved. These findings identify concrete priorities for advancing dental VLMs: precise anatomical correspondence, comprehensive finding recognition, and clinical responses grounded in the available evidence.
{
    \small
    \bibliographystyle{ieeenat_fullname}
    \bibliography{main}
}

\end{document}